\documentclass[journal, twocolumn]{IEEEtran}

\usepackage[T1]{fontenc}
\usepackage{graphicx}
\ifCLASSOPTIONcompsoc
  \usepackage[caption=false,font=normalsize,labelfont=sf,textfont=sf]{subfig}
\else
  \usepackage[caption=false,font=footnotesize]{subfig}
\fi
\usepackage[cmex10]{amsmath}
\usepackage{amssymb,amsfonts,amsthm,bm}
\usepackage{algorithm,algorithmic}
\usepackage{array,booktabs,tabularx,makecell}
\usepackage{xcolor,colortbl,arydshln}
\usepackage{calc,enumitem,nicefrac,microtype,textcomp}
\usepackage{pythonhighlight,balance}
\usepackage{cite}
\usepackage{url}
\usepackage{hyperref}

\newtheorem{theorem}{Theorem}

\begin{document}

\title{Curriculum Learning for Combinatorial Optimizations over Graphs Using K-spin Ising Model}
\author{Ming Zhu\thanks{University of Chinese Academy of Sciences, Beijing, China. E-mail: \nolinkurl{zhumingpassional@gmail.com}.}}
\markboth{}{Ming Zhu: Curriculum Learning Using K-spin Ising Model}
\maketitle

\begin{abstract}
Combinatorial optimization problems on graphs are frequently NP-hard, with the prevalence of numerous local optima posing a significant challenge to identifying high-quality solutions. This paper introduces a curriculum learning approach that leverages the k-spin Ising model to decompose a single, complex optimization problem into a sequence of simpler sub-problems. First, we propose a generalized K-spin Ising model and a method to minimize its Hamiltonian, thereby searching for the system's ground state. This framework is well-suited for NP-complete problems and effectively guides a policy network to converge towards superior local optima. Second, we develop general k-spin Ising formulations for this class of problems and present detailed implementations for two canonical examples: graph maxcut and tensor network contraction ordering (TNCO). The performance is further enhanced by integrating techniques such as curriculum learning, coordinate-wise optimization, and massively parallel sampling.

We conducted extensive evaluations that demonstrate the efficacy and efficiency of our proposed method. For the graph max-cut problem on synthetic datasets, our approach achieves performance comparable to or exceeding the state-of-the-art (SOTA) commercial solver, Gurobi, on small-scale instances (100$\sim$3,000 nodes) while delivering speedups of several hundredfold. On large-scale instances (5,000$\sim$10,000 nodes), our method surpasses Gurobi's solution quality by approximately 10\% with speedups in the order of tens. Critically, our method successfully scales to very-large-scale problems (20,000$\sim$50,000 nodes), a task where Gurobi fails. On standard benchmark datasets, our method obtains results competitive with or superior to existing approaches.
\end{abstract}


\section{Introduction}


Many combinatorial optimization problems on graphs \cite{cappart2023CO_GNN, schuetz2022combinatorial} are NP-hard, posing significant challenges to finding optimal solutions. These problems have garnered considerable attention in recent years due to the intricate topology of graphs and the fact that numerous NP-hard problems, such as graph maxcut and graph coloring, are fundamentally graph-based. Classically, these problems can be formulated as mixed integer linear programming (MILP) and addressed with traditional methods like branch-and-bound \cite{brusco2005branch}, cutting-plane algorithms \cite{marchand2002cutting}, and various metaheuristics. However, the performance of these methods often relies heavily on domain-specific expert knowledge, which can result in poor scalability. Furthermore, their typical implementation on CPUs can lead to computational inefficiency for large-scale instances.




Existing machine learning (ML) methods such as deep reinforcement learning (DRL) \cite{maei2009local_optima, bertsekas2019reinforcement} may not achieve a good policy for several reasons. First, there may exist many local optima, and DRL methods generally collect samples along trajectories and may not escape from one local optimum to another. Second, agents start collecting samples with different random seeds (i.e., initializations), and may converge to different local optima after exploration and exploitation. Therefore, these obtained policies may have wide varying performance. Third, the training data is sampled from a replay buffer; therefore, the quality of data is not guaranteed. We expect ML methods to converge to a robust and good policy. Graph neural networks (GNNs) \cite{han2023gnn_milp, chen2022GNN_LP, li2018GCN, khalil2017learning} are popular since they can represent the structure of graphs or even solve MILP. 

The challenges inherent in combinatorial optimization over graphs are threefold. First, the solution space is exceptionally large, growing exponentially with the problem size, which makes exhaustive searches computationally infeasible. Second, the objective function landscape is typically characterized by a multitude of local optima, rendering the task of identifying a high-quality local or near-global optimum particularly difficult. Third, the inherent structural properties of graphs, such as their topology and connectivity, further exacerbate the complexity of these optimization problems.





In this paper, we formulate graph-based combinatorial optimization problems as Quadratic Unconstrained Binary Optimization (QUBO) problems through the Ising model. We then extend this formulation to a k-spin Ising model, drawing inspiration from the principles of curriculum learning (CL) \cite{wang2021CLsurvey, soviany2022CLsurvey}. As our approach is inherently graph-based and unconstrained, it obviates the need for relaxation or the introduction of linear constraints. The central goal is to design a high-performance mathematical operator capable of iteratively refining the current solution.

Our methodology confers several distinct advantages. First, by employing K-spin Ising formulations and various CL techniques, we decompose a complex task into a sequence of more tractable steps, thereby reducing overall training complexity. Second, we leverage a learning-to-optimize (L2O) framework for efficient training and utilize massively parallel sampling across numerous environments to achieve high-efficiency Markov Chain Monte Carlo (MCMC) simulations. Third, we enhance scalability through coordinate-wise optimization, a process wherein one coordinate is optimized while others remain fixed, iterated until all coordinates have been refined. Collectively, these advantages enable our method to achieve performance superior to that of current state-of-the-art (SOTA) approaches. Although our GPU-based method incurs higher hardware costs than the CPU-based Gurobi solver, it avoids recurring licensing fees, potentially leading to a lower overall cost.

The remainder of this paper is organized as follows. Section~\ref{sec:background} shows the background of graph-based combinatorial optimizations (GCO) including related works.  Section~\ref{sec:K_spin_Ising} presents the K-spin Ising Formulation. Section~\ref{sec:OurMethod} describes our approach. In Section~\ref{sec:performance}, we present the performance compared with the SOTA methods. Section~\ref{sec:conclusion} concludes this work.

\section{Overview of Methods for Graph-based Combinatorial Optimizations} \label{sec:background}

In this section, we describe the background of graph-based combinatorial optimizations. We first describe classic methods (e.g., branch-and-bound and cutting plane). Then we describe common heuristics, machine learning methods, and random search methods (e.g., simulated annealing).

To solve a graph-based combinatorial optimization (GCO) problem formulated as integer linear programming (ILP), researchers may first relax the original problem to a linear programming (LP), i.e., relax integer variables to continuous ones, and then solve it using the (primal) simplex method \cite{nash2000simplex}, dual simplex method, barrier algorithm, predict-and-optimize approaches, and their parallelized versions on multi-core CPU/GPU, etc. However, the obtained solution may not be all integers. Branch-and-bound and cutting plane are two standard methods to obtain integer solutions. ILP has the \textit{canonical form}:
\begin{equation}\label{IP_formulation}
\begin{split}
    \min &~ \bm{c}^T \bm{x} \\
    \text{s.t.}~&\bm{A} \bm{x} \leq \bm{b}, \\
    &\bm{x} \geq 0, \\
    & \bm{x} \in \mathbb{Z}^n,
\end{split}
\end{equation}
where $\bm{x}$ is a vector of $n$ decision variables, $\bm{c}$ is a vector of $n$ coefficients for $\bm{x}$ in the objective function, $\bm{A} \in \mathbb{R}^{m \times n}$ and $\bm{b} \in \mathbb{R}^m$ together denote $m$ linear constraints, and $\bm{x} \in \mathbb{Z}^n$ implies that we are interested in integer solutions. Let $\bm{x}^*$ denote the optimal solution and $f^*$ denote the corresponding objective value.

\subsection{Heuristic Methods}
\label{sec:heuristic_greedy}

\textbf{Greedy algorithm} can be characterized as being short sighted, and also as non-recoverable. In each iteration, it chooses an action that seems best at a given moment and then (recursively) solve the remaining sub-problems. Take graph maxcut problem as an example, it starts from empty set $S = \emptyset$ and constructs a solution based on the current partial solution $S$, by maximizing some evaluation function $Q(\cdot)$ (i.e., objective value). This process continues until a complete solution is obtained.

\textbf{Local search} starts with an initial solution and searches a better neighboring solution. It improves the current solution iteratively: If a better solutions is found, it replaces the current one and the search continues, and returns a locally optimal solution otherwise. Take graph maxcut problem as an example, in each iteration, it searches for the node that can improve cut value the most.

\textbf{Simulated annealing} \cite{dowsland2012simulated} is a prominent probabilistic technique inspired by the metallurgical process of annealing, where a material is heated to a high temperature and then slowly cooled to increase the size of its crystals and reduce their defects, thereby minimizing its energy state. The algorithm operationalizes this physical analogy to find a global minimum of a given objective function.





\subsection{Machine Learning Methods}

Current machine learning methods usually use DRL for learning heuristics in solving combinatorial optimization problems, including greedy and local search. Dai et al. \cite{khalil2017learn_greedy} proposed an approach to learn greedy algorithms that exploit the structure of such recurring problems, which combines DRL and graph embedding. Chen et al. \cite{chen2019RL_CO} proposed a method to learn a DRL policy to pick heuristics and guide the local search to obtain a better neighbor solution. Most of these methods build MDP models for GCO problems and then combine graph embedding \cite{dai2016structure2vec} and DRL to obtain the policy. The process starts from a partial solution, and a new node is added iteratively until the whole solution is obtained. Different from the above methods, our methods start from a whole solution and we refine it to a better one iteratively. Therefore, we can limit the number of feasible solutions within predefined time, and improve the quality of solutions using more iterations.

Graph neural networks (GNNs) \cite{han2023gnn_milp, chen2022GNN_LP} can effectively learn the feature representations of nodes, edges, and the statistics over the whole graph. Han et al. \cite{han2023gnn_milp} used GNNs to predict the marginal probability of each variable, and then search for the best feasible solution in MILP problems. Chen et al. \cite{chen2022GNN_LP} showed that GNNs can reliably predict feasibility, boundedness, and an optimal solution for each linear programming in a broad class. As a type of GNNs, graph convolutional networks (GCNs) \cite{li2018GCN} are used to predict, for each node, the likelihood that it belongs to the optimal solution. GNNs can be used as policy networks for GCO problems, however, they may not handle large scale GCO problems since the embedding requires a large amount of memory.


As the algorithm progresses, the temperature is gradually decreased according to a ``cooling schedule". This reduction in temperature decreases the probability of accepting worse solutions, causing the search to become more focused around promising areas of the solution space. This process continues until the temperature reaches a minimum value, or the system has ``frozen" at which point the algorithm is expected to have settled into a state of minimum energy, corresponding to the global or a high-quality local optimum. It is noteworthy that classical implementations of simulated annealing are typically executed on CPUs and explore neighboring solutions in a sequential manner.



Different from existing methods, our method learns simulated annealing using neural networks for GCO problems. We formulate a GCO problem as a quadratic unconstrained binary optimization (QUBO) using the K-spin Ising model, which is modified from the Ising model. It is built based on a graph and has no constraints; therefore, it does not require relaxation or the addition of linear constraints. We use neural networks to learn the probability of each variable existing in the optimal solution, which can be sped up by GPUs. Our method focuses on designing a high-performance mathematical operator which refines the current whole solution to a better one. This process iterates until convergence or until the number of iterations reaches a predefined number.


\section{Graph-based Combinatorial Optimizations Using K-spin Ising Formulation}
\label{sec:K_spin_Ising}

\begin{figure}[t]
    \centering
    \includegraphics[scale=0.45]{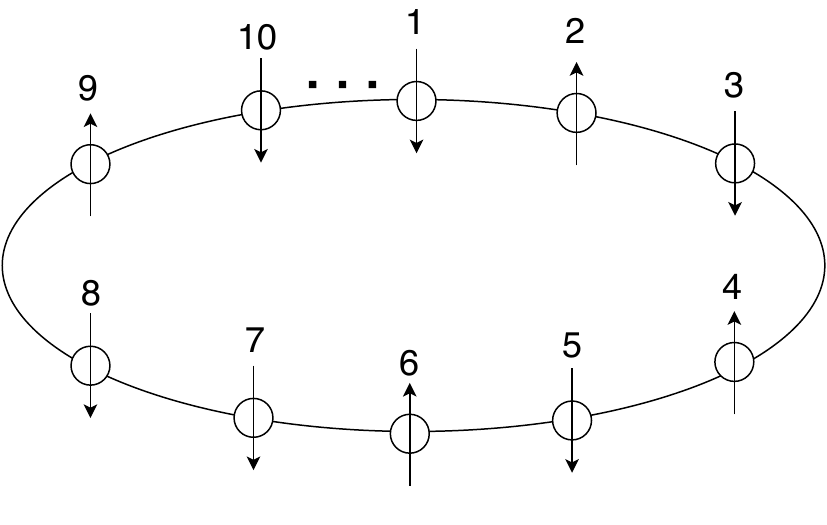}
    \caption{Ising model with the shape of ring.}
    \label{fig:Ising_model}
\end{figure}

First, we take the graph maxcut problem to describe the Ising formulation. Then we extend it to a K-spin Ising formulation inspired by a CL approach.


\subsection{Ising Formulation} \label{sussec:Ising}

Consider a 1D Ising model \cite{cipra1987introduction} with a ring structure and an external magnetic field $h_i$, as shown in Fig.~\ref{fig:Ising_model}, there are $N$ nodes with $(N + 1) = 1 ~\text{mod}~ N$; a node $i$ has a spin $\bm{x}_i \in \{ +1, -1 \}$ (where $+1$ for up and $-1$ for down). Two adjacent sites $i$ and $i + 1$ have an energy $w(i, i + 1)$ or $-w(i, i + 1)$ if they have the same direction or different directions, respectively.

The whole system will evolve into the ground state with the minimum Hamiltonian:
\begin{eqnarray}\label{ising_hamiltonian}
    && \min~ H = \underbrace{- \sum^N_{i = 1} h_i \bm{x}_i}_{H_A} ~~ \underbrace{- \alpha \, \sum^N_{i = 1} w(i, i+1) \bm{x}_i \bm{x}_{i+1} }_{H_B},
\end{eqnarray}
where $\alpha > 0$ is a weight, $H_A$ is defined on nodes, and $H_B$ is defined on nodes' interactions.


\begin{figure*}[ht]
    \centering
    \includegraphics[scale=0.24]{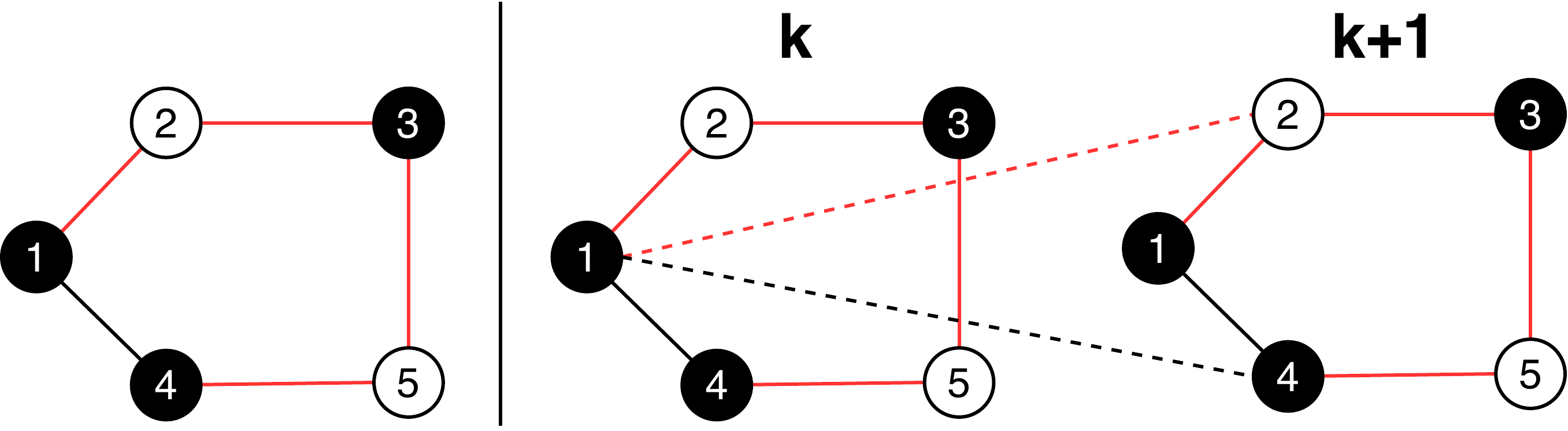}
    \caption{Graph maxcut problem, Ising model (left) vs. K-spin Ising model (right).}
    \label{fig:maxcut}
\end{figure*}

Take the graph maxcut problem as an example. Given a graph $G = (V, E, w)$ where $V$ is a set of nodes, and $E$ is a set of edges, and $w(i, j)$ is a weight between node $i$ and $j$, and $w(i, j) > 0$ if $(i, j)$ is an edge and 0 otherwise, split $V$ into two subsets $V^+$ (with edge set $E^+$) and $V^-$ (with edge set $E^-$), and the cut set is $\delta = \{(i, j) | i \in V^+, j \in V^- \}$. The goal is to maximize the cut value as follows:
\begin{equation}\label{ising_graph_maxcut}
    \max \sum_{(i, j) \in \delta} w(i, j).
\end{equation}
Reformulating it as an Ising model where each node is a spin with value $\{-1, + 1\}$. Minimizing the following Hamiltonian is equal to (\ref{ising_graph_maxcut}) since
\begin{equation}\label{graph_maxcut_ising_hamiltonian}
\begin{split}
 \min_{\bm{x}} H(\bm{x}) &= \sum_{(i, j) \in E}  w(i, j) x_i x_j   \\
 & = \sum_{(i, j) \in E^+}  w(i, j) + \sum_{(i, j) \in E^-}  w(i, j)  - \sum_{(i, j) \in \delta}  w(i, j)   \\
& = \sum_{(i, j) \in E}  w(i, j)- 2 \sum_{(i, j) \in \delta}  w(i, j),
\end{split}
\end{equation}
where $\sum_{(i, j) \in E}  w(i, j)$ is a constant, $x_i x_j = 1$ if $(i, j) \in E^+$ or $E^-$ and $x_i x_j = -1$ otherwise.

For an illustrative example in the left graph of Fig.~\ref{fig:maxcut}, the edge set is $E = \{(1,2),(1,4),(2,3), (2,4), (3,5) \}$ and the weights are $w(1,2) = w(1,4) = w(2,3) = w(2,4) = w(3,5) = w(4,5) = 1$. The edge set of black nodes is $E^+ = \{ (1,4) \}$, and The edge set of white nodes is $E^- = \emptyset $. The edges connect the two subsets are $\delta = \{(1,2),(2,3), (2,4), (3,5), (4, 5) \}$. The solution is $\bm{x} \in \{-1, +1\}^5$ and its Hamiltonian in (\ref{ising_hamiltonian}) becomes
\begin{equation}
    \min_{\bm{x}} H(\bm{x}) = \bm{x}_1\bm{x}_2 + \bm{x}_1\bm{x}_4 + \bm{x}_2\bm{x}_3 + \bm{x}_2\bm{x}_4+\bm{x}_3\bm{x}_5+\bm{x}_4\bm{x}_5.
\end{equation}

\subsection{K-spin Ising Formulation}

For the right graph in Fig.~\ref{fig:maxcut}, we add edges for the $k$-th and $(k + 1)$-th iterations. Take node 1 as an example, in the $k$-th iteration, node 1 connects node 2, so we set node 2 of the $(k + 1)$-th iteration as the end point denoted by the red dash line, and in similar, we set node 4 of the $(k + 1)$-th iteration as the end point denoted by the black dash line. The $1$st and $2$nd steps have the follow Hamiltonian
\begin{equation}\label{eqn:K_spin_ising_maxcut}
\begin{aligned}
    &\min_{\bm{x}} H(\bm{x}^1,\bm{x}^{2})
      = H(\bm{x}^1) + H(\bm{x}^{2}) \\
    &\quad + \bigl(\bm{x}^1_1\bm{x}^{2}_2 + \bm{x}^1_1\bm{x}^{2}_4
      + \bm{x}^1_2\bm{x}^{2}_1 + \bm{x}^1_2\bm{x}^{2}_3 \\
    &\qquad {}+ \bm{x}^1_2\bm{x}^{2}_4 + \bm{x}^1_3\bm{x}^{2}_2
      + \bm{x}^1_3\bm{x}^{2}_5 + \bm{x}^1_4\bm{x}^{2}_2 \\
    &\qquad {}+ \bm{x}^1_4\bm{x}^{2}_5 + \bm{x}^1_5\bm{x}^{2}_3
      + \bm{x}^1_5\bm{x}^{2}_4\bigr).
\end{aligned}
\end{equation}

We extend the Ising model to the K-spin Ising model, and the Hamiltonian is:
\begin{equation}\label{eqn:KHamiltonian}
\begin{aligned}
    &\min_{\bm{x}^1,\cdots,\bm{x}^K} H(\bm{x}^1,\cdots,\bm{x}^K) \\
    &\quad = \sum_{k = 1}^{K} H_A(\bm{x}^k)
      + \sum_{k = 1}^{K} H_B(\bm{x}^k) \\
    &\qquad {}+ H_C(\bm{x}^1,\cdots,\bm{x}^K),
\end{aligned}
\end{equation}
where $H_C(\bm{x}^1, \cdots, \bm{x}^K)$ is a new term that measures the interactions along iterations and is defined as
\begin{eqnarray}
    && \hspace{-0.34in} \min_{\bm{x}^1, \cdots, \bm{x}^K} H_C(\bm{x}^1, \cdots, \bm{x}^K) = \sum_{k = 1}^{K} \sum_{i_1 \in V^1} \cdots \sum_{i_k \in V^k} J_{i_1\cdots i_{k}}  \bm{x}_{i_1}^1 \cdots \bm{x}_{i_{k}}^k, \label{enq:K_spin_Ising_Hc} \nonumber \\
\end{eqnarray}
where $J_{i_1\cdots i_{k}} = \sum_{k=2}^{K} \gamma^{K-k} w(i_1, i_{2}) \cdots w(i_{k-1}, i_{k})$. The nodes, solution, and reward in Ising model and K-spin Ising model is shown in Table~\ref{table:graph_maxcut_K_spin_Ising_model}.

\begin{table*}[ht]
\caption{Graph maxcut using K-spin Ising model.}
    \centering
\begin{tabular}{|c|c||c|c|}
\hline
\multicolumn{2}{|c||}{Graph Maxcut} & \multicolumn{2}{c|}{Graph maxcut using K-spin Ising model}\\
\hline
Nodes & $i \in V $  & Nodes & $i_k \in V $, $k=1,...,K$ \\
\hline
Solution & $\bm{x} \in \{-1, +1\}^N$& Solutions & $\bm{x}^1, \cdots, \bm{x}^K \in \{-1, +1\}^N$ \\
\hline
Reward & $J_{ij} = w(i, j)$  & Path reward & $J_{i_1\cdots i_{K}} = \sum_{k=2}^{K} \gamma^{K-k} w(i_1, i_{2}) \cdots w(i_{k-1}, i_{k}) $  \\
\hline
\end{tabular}
\label{table:graph_maxcut_K_spin_Ising_model}
\end{table*}

\section{Our Method for Graph-based Combinatorial Optimizations} \label{sec:OurMethod}

\subsection{Overview}

\begin{figure}[t]
    \centering
    \includegraphics[scale=0.45]{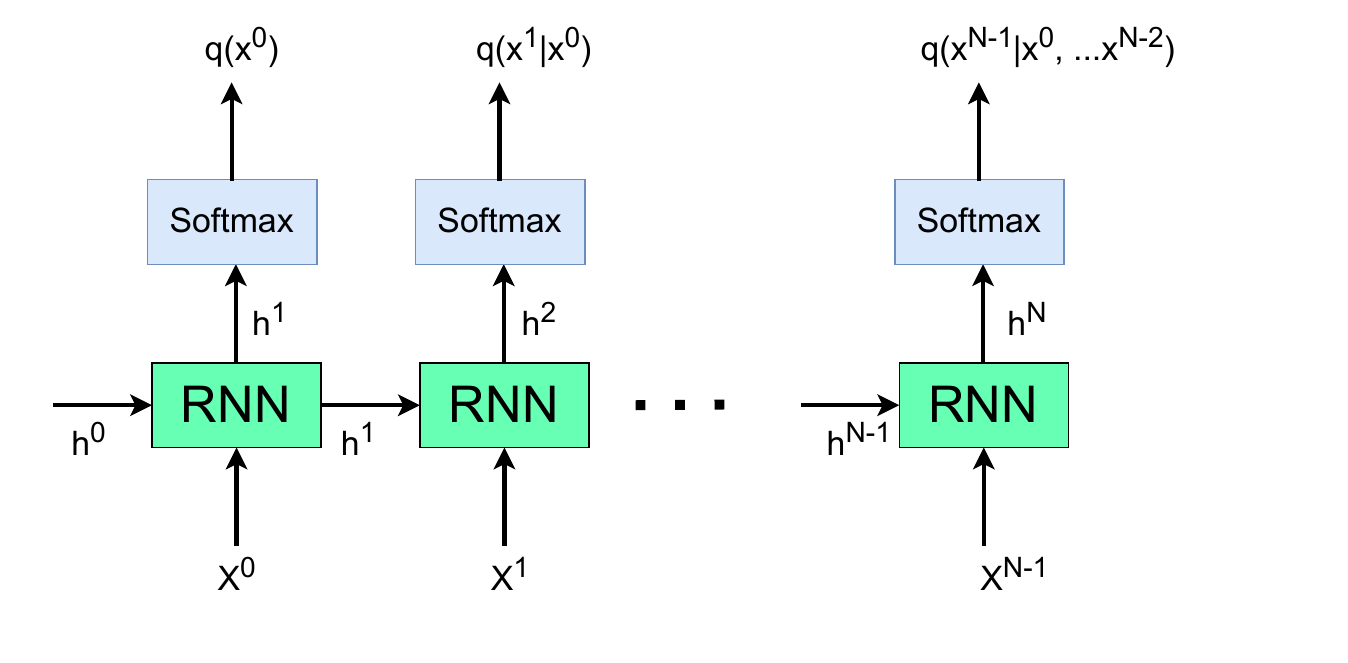}
    \caption{The representation of the probability $q(\bm{x})$ using RNN.}
    \label{fig:RNN}
\end{figure}

The joint probability of spins $\bm{x} \in \{-1, +1\}^N$ follows the Boltzmann distribution $p(\bm{x}) = \frac{1}{Z} e^{- \beta H(\bm{x})}$, where $\beta = \frac{1}{T}$, $T$ is the temperature, and $Z$ is an unknown partition function. We assume $q(x)$ is the policy we will generate, and we aim to minimize the difference between $q(x)$ and $p(x)$ by the KL-divergence:
\begin{eqnarray}
     D_{KL} (q || p) &=&  \sum_{\bm{x}} \ln q(\bm{x}) (\frac{q(\bm{x})}{p(\bm{x})}) = \beta(F_q - F),  \label{eqn:d_kl}
\end{eqnarray}
where $F$ is the ground-state energy and is a constant, and
\begin{eqnarray}
    && \hspace{-0.21in} F_q = \frac{1}{\beta} \sum_{\bm{x}} q(\bm{x}) [\beta H(\bm{x}) + \ln q(\bm{x})]. \label{eqn:F_q}
\end{eqnarray}
Minimizing the KL-divergence $D_{KL} (q || p)$ in (\ref{eqn:d_kl}) is equivalent to minimizing $F_q$ in (\ref{eqn:F_q}). Next, we write the policy $q(x)$ utilizing the conditional probability by the chain rule:
\begin{eqnarray}
    && \hspace{-0.21in} q(\bm{x}) = \Pi ^{N - 1} _{j = 0} q(\bm{x}^j | \bm{x}^0, \ldots, \bm{x}^{j - 1}),
\end{eqnarray}
where $\bm{x}^j$ is the $j$-th element of $\bm{x}$. As illustrated in Fig.~\ref{fig:RNN}, we use recurrent neural networks (RNN) together with the softmax layers to representation the probability $q(\bm{x})$.


The training of neural networks for Graph-based Combinatorial Optimization (GCO) problems is approached by minimizing a defined objective function. A significant class of NP-complete problems can be formulated using the Ising model. Accordingly, we formulate the GCO problem within the Ising framework, which transforms it into a Quadratic Unconstrained Binary Optimization (QUBO) problem \cite{lewis2017QUBO}. The objective function derived from this QUBO formulation is subsequently employed as the loss function for training the neural networks.


A primary challenge in GCO problems is the existence of numerous local optima, which complicates the acquisition of high-quality solutions. To specifically address the issues of complexity, scalability, and data efficiency, we employ a combination of three advanced techniques: Curriculum Learning (CL), coordinate-wise optimization, and massively parallel sampling. CL mitigates complexity and aids in locating superior local optima. Coordinate-wise optimization substantially improves scalability, enabling the optimization of neural networks with tens of thousands of parameters or more. Finally, massively parallel sampling, executed on Graphics Processing Units (GPUs), facilitates high-efficiency data collection by constructing numerous simulation environments concurrently.

\subsection{Curriculum Learning Framework for Combinatorial Optimization} \label{subsec:CL}

The application of machine learning to combinatorial optimization problems often involves navigating vast and highly non-convex search spaces, where standard training methods are prone to premature convergence to suboptimal solutions. To address this fundamental challenge, this work proposes a sophisticated training paradigm rooted in the principles of Curriculum Learning (CL) \cite{bengio2009curriculum} . The core thesis of CL is that a model can achieve superior performance and efficiency if it is trained on a carefully structured sequence of tasks, beginning with simple examples and progressively advancing to more complex ones. Our framework operationalizes this principle through two synergistic, dynamically-controlled mechanisms: progressive parameter unfreezing, and adaptive iteration scheduling with solution refinement.

\textbf{Mechanism 1: progressive parameter unfreezing.} This technique directly manipulates the effective complexity of the optimization landscape by modulating the number of trainable parameters in the model. It is not merely a heuristic but a principled method for decomposing a high-dimensional, intractable problem into a sequence of manageable, lower-dimensional sub-problems.

Initial phase: constrained, low-dimensional optimization. In the initial training phase, a substantial portion of the model's parameters—for instance, 90\%—are rendered immutable or ``frozen." This strategic constraint forces the optimization algorithm to operate within a drastically simplified subspace of the overall solution space.

Theoretical motivation: From an optimization perspective, this reduces the ``degrees of freedom" effectively smoothing the optimization landscape. With fewer parameters to adjust, the landscape has fewer dimensions and therefore fewer opportunities for the optimizer to become trapped in complex local minima or narrow ravines. The model is compelled to learn the most salient, high-level features or a coarse approximation of the optimal solution structure first.



This process can be executed by gradually decreasing the ratio of frozen parameters, thereby incrementally increasing the dimensionality of the trainable space. This expansion allows the model to refine its previously learned coarse solution. With access to more parameters, it can now learn more intricate features, model more complex relationships, and make subtler adjustments, moving from a rough sketch to a detailed portrait.


\textbf{Mechanism 2: adaptive iteration scheduling with solution refinement.} This mechanism governs the allocation of computational effort, ensuring that each stage of the curriculum is optimized effectively without being wasteful. It also incorporates a crucial solution-sharing strategy to leverage progress across stages. A static number of training iterations is ill-suited for a curriculum-based approach. The optimal training duration is intrinsically linked to the complexity of the problem at hand.

Early stages: In the initial, low-dimensional phases, the optimization problem is simpler, and convergence is rapid. A prolonged training duration here would not only yield diminishing returns but also poses a risk of overfitting to the simplified sub-problem, potentially biasing the solution in a way that hinders later stages. Therefore, a smaller number of iterations is both sufficient and efficient.

Later stages: As more parameters become active, the optimization landscape grows more complex, necessitating a longer training duration to allow the optimizer sufficient time to explore the expanded space and converge to a refined solution. Consequently, our protocol incrementally increases the number of training iterations in lockstep with the increase in model complexity.



This technique has several advantages. It ensures that the computational effort of the next stage is focused on refining already high-potential solution candidates, rather than starting the search anew. Furthermore, by carrying forward multiple candidates, the framework maintains a diversity of promising solutions. This acts as a powerful hedge, reducing the risk that the model prematurely commits to a single, ultimately suboptimal path that appeared promising in a simplified context. This population-based refinement strategy promotes a more robust and comprehensive exploration of the search space.

\subsection{Coordinate-wise Optimization} \label{subsec:CWO}

Coordinate-wise optimization splits the optimization variables to multiple subsets and iteratively optimizes each subset while holding the others fixed. In the approach for GCO problems, the neural networks we used may have tens of thousands of parameters, and optimizing them is a challenge. Therefore, we use an optimizer which operates coordinate-wise on the parameters of the objective function. We use a compact  network which focuses on a single coordinate to define an optimizer and share parameters over different parameters of the optimizee.

To navigate this high-dimensional challenge, we depart from conventional, hand-designed optimizers like Adam. Instead, we adopt a meta-learning paradigm by designing a learned optimizer that operates in a coordinate-wise fashion. The central innovation is to employ a secondary, compact neural network to learn the optimization update rule itself. This ``meta-optimizer" is designed to be both efficient and powerful, sharing its parameters across all the parameters of the primary network (the ``optimizee").

We employ a long-short-term memory (LSTM) network. One desirable property of LSTM is that we leverage the momentum to escape from local optima, which is helpful in non-convex optimization. LSTM takes as input the optimizee gradients for a coordinate and the previous hidden state, and takes as output the update for the corresponding optimizee parameter. LSTM learns the dynamic update rules based on history of gradients, similar to momentum. The choice of an LSTM is deliberate and motivated by its proven ability to model complex temporal sequences and maintain a long-term memory, which we leverage to inform the optimization process.

The LSTM's hidden state functions as a highly sophisticated and adaptive momentum term. Whereas the momentum in classical optimizers (e.g., SGD with momentum) is governed by a simple exponential moving average with a fixed decay hyperparameter, the LSTM learns to dynamically modulate its ``momentum" based on the observed history of gradients. It can learn when to accelerate in a consistent direction, when to dampen updates to prevent oscillation, and when to apply a large update to escape a flat region.


In essence, we train the LSTM to discover its own highly effective, data-driven optimization algorithm from scratch. It learns a dynamic update rule that is implicitly tailored to the specific characteristics of the optimization problem, granting it a level of adaptability and expressive power that surpasses that of conventional fixed-form optimizers.



\subsection{Massively Parallel Sampling}

\begin{table*}[tbp]
\centering
\scriptsize
\begin{tabular}{lp{0.75\textwidth}}
  \toprule
  \textbf{Algorithm 1}: Pseudocode of Our Method\\
  \toprule
  \textbf{Input}: $L$ (number of epochs), $\bm{x}_0$ (initial solution, decision of variables), $K$ (number of steps), \\
  \hspace{0.4in}T (temperature), $M$ (number of environments), $\eta$ (learning rate)  \\
  \textbf{Training:} train policy network $\pi_{\theta}$ \\
  01: Encode each node to a vector; \\
  02: Randomly initialize policy network $\pi_{\theta}$;\\
  03: \textbf{for} $k=1, \ldots, K$  \\
  04: \qquad$T = T (1 - \frac{k}{K})$; \\
  05: \qquad \textbf{for} epoch $l=1, \ldots, L$ \\
  06: \qquad\qquad Calculate the number of iterations $I$ using Mechanism 2;\\
  07: \qquad\qquad \textbf{for} env $m=1, \ldots, M$ in parallel; // Massively Parallel Sampling\\
  08: \qquad\qquad\qquad \textbf{for} iteration $i=1, \ldots, I$ \\
  09: \qquad\qquad\qquad\qquad Search a new solution $\bm{x}_i$ based on $\bm{x}_{i - 1}$ using Mechanism 1; \\
  10: \qquad\qquad\qquad\qquad Calculate $F_q$ in (\ref{eqn:F_q}) using probability $q_i = \pi_{\theta}(\bm{x}_m)$; \\
  11: \qquad\qquad Calculate $\nabla_{\theta} F_q$ using learning-to-optimize (L2O); \\
  12: \qquad\qquad $\theta = \theta + \eta \nabla_{\theta} F_q$ // Coordinate-wise Optimization; \\
   \textbf{Inference}:  \\
  13: Generate $M$ random vectors $\bm{x}_i$, $i=1,...,M$ in parallel; \\
  14: Obtain their probabilities by $q_i = \pi_{\theta}(\bm{x}_i)$, $i=1,...,M$ in parallel; \\
  15: Pick the solution $\bm{x}^*$ with the maximum probability $q_i$, $ i=1,...,M$ ; \\
  \textbf{Output}: $\bm{x}^*$. \\
  \bottomrule
\end{tabular}
\end{table*}

Machine learning requires a large amount of data for training and generally sampling is the bottleneck. We use massively parallel sampling \cite{rudin2022parallel} as Markov chain Monte Carlo (MCMC) simulations to improve the sampling efficiency. We build many environments (say several hundred or thousands) on one/each GPU and each environment samples data in parallel during implementation.

We generate and forward paths to the environments at each step. Each environment performs the task according to the given graph, yielding the next state and computing the objective function from $k$-th to $(k + 1)$-th graph. We collect these transitions and store them in the replay buffer for training. This design exploits parallelization to optimize the efficiency of data collection within the simulation environment. This technique provides more robust data within a short time and greatly speeds the training process.

In GPU-based massively parallel environments, we utilize the vmap function of PyTorch, which can map operations over some dimension (i.e., $N$) onto parallel GPU cores, exploiting the parallelism of operations. In multiple-GPU scenario, we use pmap of PyTorch. Therefore, we construct massively parallel environments and provide GPU optimization via vmap. The use of vmap for the $step$ function is as follows:
	\begin{eqnarray}
	&& \hspace{-0.4in} step\_vmap = vmap(step, in\_dims = 0, out\_dims = 0),
	\end{eqnarray}
	where $in\_dims$ is the dimension of the parallel environments, and $out\_dims$ is the output dimension.

\subsection{Pseudocode of Our Method}

We use policy gradient methods instead of Q-function, which  is not well defined since it may diverge in CO problems. The pseudocode of our method is shown in Alg.~1. Lines 1 $\sim$ 12 show the training stage, where we build M environments in each epoch, and then train the neural networks. Lines 13 $\sim$ 14 show the inference stage.

Line 1 is the graph embedding using sturcture2vec \cite{dai2016structure2vec}. Line 4 shows the decreasing of temperature over iterations like simulated annealing. Line 6 calculate the number of iterations using Mechanism 2. Line 7 builds multiple parallel environments. Line 9 searchs a new solution using Mechanism 1. Line 10 calculates the objective function $F_q$, which includes the K-spin Ising formulation in (\ref{eqn:KHamiltonian}). Line 11 calculates gradients using learning-to-optimize (L2O). Line 12 uses coordinate-wise optimization to update the policy. Lines 13 $\sim$ 15 show the inference stage. The details of two mechanisms in curriculum learning are not shown considering of the limited pages, which are simple. In massively parallel sampling, all environments collects samples in parallel, so that a large number of samples are obtained within short time.


\section{Performance Evaluation} \label{sec:performance}

We show the results for two problems: graph maxcut and  tensor network contraction ordering (TNCO). The TNCO problem is described as follows. Given a graph representing a tensor network, where a node represents a tensor, an edge represents a contraction operation, and the weight is the contraction cost defined as the number of multiplications. The goal is to find a contraction ordering path with minimum cost.


We implement our method and comparisons on a Linux server with eight NVIDIA A6000 GPUs (48 GB memory) and four AMD EPYC 7773X 64-Core CPUs (2.74 GHz, 1024 GB). We use PyTorch as our machine learning framework.

The parameter settings are as follows. The learning rate $\eta$ is $3 \times 10^{-5}$, and the number of epochs $L$ is 100, the number of steps $K$ is 1000, and the initialized temperature $T$ is 100. The number of GPU-based parallel environments $M$ is 2048.


\subsection{Ablation Studies}

\begin{table}[H]
\scriptsize
\centering
\setlength{\tabcolsep}{4pt} 
\caption{Ablation studies: objective values for graph maxcut on the Gset dataset.}
\begin{tabular}{|c|c|c|cccc|}
\hline
Graph & Nodes & Edges & NoCL & NoParallel & NoCWO & Full\\
\hline
G14 & $800$ & $4694$ & $\bm{3064}$ & $\bm{3064}$ & $\bm{3064}$ & $\bm{3064}$ \\
G22 & $2000$ & $19990$  & $13026$ & $13175$ & $13357$  & $\bm{13359}$ \\
G50 & $3000$ & $6000$ & $5876$ & $5872$ & $\bm{5880}$ & $\bm{5880}$ \\
G55 & $5000$ & $12468$ & $10286$ & $10282$ & $\bm{10297}$ & $\bm{10297}$\\
G72 & $10000$ & $20000$ & $6950$ & $6849$ & $6967$ & $\bm{7007}$ \\
\hline
\end{tabular}
\label{tab:Ablation}
\end{table}

To validate the effectiveness of our method, we compare our complete method ``Full" to three variants. The first variant ``NoCL" does not use our CL framework in subsection \ref{subsec:CL}. The second variant ``NoParallel" uses single environment for sampling instead of parallel sampling. The third ``NoCWO" uses conventional Adam optimization instead of coordinate-wise optimization in subsection \ref{subsec:CWO}.

As shown in Table~\ref{tab:Ablation}, we see that our full method outperforms other methods. In the first instance G14, which has the fewest nodes and edges over all instances, all methods achieve the best performance. However, when the number of nodes and edges increases, these methods have different performance. In most instances, ``NoCWO" is better than ``NoCL" and ``NoParallel", since the technique of CL and parallel sampling play a more important role than coordinate-wise optimization. In larger instances, we can also see the advantages of our full method.

\subsection{Results for Graph Maxcut}

\begin{table}[tbh]
\tiny
\centering
\setlength{\tabcolsep}{1.5pt}
\renewcommand{\arraystretch}{0.9}
\caption{Objective values for graph maxcut on synthetic instances}
\begin{tabular}{|c|c|c|c|c|c|c|}
    \hline
      \makecell{Nodes} & \makecell{Edges} & \makecell{MCPG} & \makecell{Gurobi} & \makecell{Ours} & \makecell{Obj improvement} & \makecell{Speedup} \\
    \hline
      $100$ & 460 & $\bm{336}$ (4s) & $336$ (494s) & $\bm{336}$ (4s) & $+0\%$ & $123.50\times$ \\
     \hline
      $300$  & 2036 & $\bm{1419}$ (7s) & $1405$ (3600s) & $\bm{1419}$ (7s) & $+1.00\%$ & $514.29\times$ \\
    \hline
      $500$  & 3624 & $\bm{2508}$ (7s) & $2477$ (3600s) & $\bm{2508}$ (7s) & $+1.25\%$ & $514.29\times$\\
    \hline
      $700$ & 4036 & $\bm{2896}$ (9s) & $2862$ (3600s) & $\bm{2896}$ (9s) & $+1.19\%$ & $400.00\times$\\
    \hline
      $900$  & 5122 & $\bm{3690}$ (10s) & $3600$ (3600s) & $\bm{3690}$ (10s) & $+2.50\%$ & $360.00\times$ \\
    \hline
      $1000$ & 6368 & $\bm{4497}$ (11s) & $4447$ (3600s) & $\bm{4497}$ (11s) & $+1.12\%$ & $327.27\times$ \\
    \hline
      $3000$  & 25695 & $\bm{17340}$ (35s) & $17123$ (3600s) & $17324$ (35s) & $+1.13\%$ & $102.86\times$ \\
     \hline
      $5000$  & 50543 & $\bm{33308}$ (60s) & $30081$ (3600s) & $\bm{33308}$ (60s) & $+10.73\%$ & $60.00\times$ \\
     \hline
      $7000$  & 79325 & $\bm{51656}$ (92s) & $46514$ (3600s) & $51648$ (92s) & $+11.04\%$ & $39.13\times$ \\
     \hline
      $9000$  & 96324 & $61085$ (109s) & $58066$ (3600s) & $\bm{61121}$ (109s) & $+10.80\%$ & $33.03\times$ \\
     \hline
      $10000$  & 100457 & $66284$ (123s) & $59694$ (3600s) & $\bm{66337}$ (123s) & $+11.13\%$ & $29.27\times$ \\
      \hline
      $20000$  & 205364 & $134622$ (211s) & $-$ (3600s) & $\bm{134824}$ (211s) & $-$ & $-$ \\
      \hline
      $30000$  & 382579 & $243652$ (406s) & $-$ (3600s) & $\bm{243817}$ (406s) & $-$ & $-$ \\
      \hline
      $40000$  & 536521 & $340006$ (549s) & $-$ (3600s) & $\bm{340042}$ (549s) & $-$ & $-$ \\
      \hline
      $50000$  & 652899 & $386759$ (568s) & $-$ (3600s) & $\bm{386893}$ (568s) & $-$ & $-$ \\
    \hline
\end{tabular}
\label{tab:maxcut_result_synthetic}
\end{table}

\begin{table}[htb]
\tiny
\centering
\setlength{\tabcolsep}{1pt} 
\caption{Objective values for graph maxcut on the Gset dataset.}
\begin{tabular}{|c|c|c|ccccccccc|c|}
\hline
Graph & Nodes & Edges & BLS & DSDP & KHLWG & RUN-CSP & PI-GNN & MCPG & Gurobi & Ours & Improve \\
\hline
G14 & $800$ & $4694$ & $\bm{3064}$ & $-$ & $2922$ & $3061$ & $2943$ & $\bm{3064}$ & $3060$ & $\bm{3064}$ & $+0\%$ \\
G15 & $800$ & $4661$ & $\bm{3050}$ & $2938$ & $\bm{3050}$ & $2928$ & $2990$ & $\bm{3050}$ & $3047$ & $\bm{3050}$ & $+0\%$ \\
G22 & $2000$ & $19990$ & $\bm{13359}$ & $12960$ & $\bm{13359}$ & $13028$ & $13181$ & $\bm{13359}$ & $13354$ & $\bm{13359}$ & $+0\%$ \\
G49 & $3000$ & $6000$ & $\bm{6000}$ & $\bm{6000}$ & $\bm{6000}$ & $\bm{6000}$ & $5918$ & $\bm{6000}$ & $\bm{6000}$ & $\bm{6000}$ & $+0\%$ \\
G50 & $3000$ & $6000$ & $\bm{5880}$ & $\bm{5880}$ & $\bm{5880}$ & $\bm{5880}$ & $5820$ & $\bm{5880}$ & $\bm{5880}$ & $\bm{5880}$ & $+0\%$ \\
G55 & $5000$ & $12468$ & $10294$ & $9960$ & $10236$ & $10116$ & $10138$ & $10296$ & $10283$ & $\bm{10297}$ & $+0.03\%$ \\
G70 & $10000$ & $9999$ & $9541$ & $9456$ & $9458$ & $-$ & $9421$ & $9578$ & $9546$ & $\bm{9583}$ & $+0.44\%$ \\
G72 & $10000$ & $20000$ & $6953$ & $6836$ & $6897$ & $-$ & $6955$ & $7006$ & $7001$ & $\bm{7007}$ & $+0.01\%$ \\
G77 & $14000$ & $28000$ & $9831$ & $9853$ & $9824$ & $-$ & $9864$ & $9931$ & $9910$ & $\bm{9938}$ & $+0.07\%$ \\
G81 & $20000$ & $40000$ & $13973$ & $13835$ & $9458$ & $-$ & $9421$ & $14030$ & $13972$ & $\bm{14048}$ & $+0.13\%$ \\
\hline
\end{tabular}
\label{tab:maxcut_result_gset}
\end{table}



Table~\ref{tab:maxcut_result_synthetic} shows the result on synthetic data with the number of nodes is from $100$ to $50,000$. We compare our approach with the SOTA solver Gurobi \cite{2023gurobi} (time limit is set to 1 hour) and SOTA RL method MCPG \cite{chen2023mcpg}. The last two columns show the objective value improvement and speedup compared with Gurobi. For the instances with $100 \sim 3,000$ nodes, our approach has a litter better performance as Gurobi with the speedup of $100\times \sim 500 \times$. For the instances with $5,000 \sim 10,000$ nodes, the performance of our approach is about $10\%$ better than Gurobi. For the instances with $20,000$ nodes, Gurobi cannot obtain any solution, but our approach obtains solutions within 4 minutes. To compare our method with MCPG, we set the same running time. We see that our method has better performance than MCPG in most instances. We see that our method has good scalability: our method is a little better than Gurobi in small-scale problems, but outperforms Gurobi in large-scale problems with tens of speedup.

Table~\ref{tab:maxcut_result_gset} presents results of our method and 6 compared approaches for seven instances from Gset \cite{2023gset}. The compared methods include, SDP (DSDP) \cite{choi2000solving}, breakout local search (BLS) \cite{benlic2013breakout}, Tabu search (KHLWG) \cite{kochenberger2013solving}, recurrent GNN (RUN-CSP) \cite{toenshoff2021graph}, physical-inspired GNN (PI-GNN) \cite{schuetz2022combinatorial}, MCPG \cite{chen2023mcpg}, and Gurobi. Compared to the best-known solution, our approach has the same performance in the first five instances, and has better performance in the last five instances.





\subsection{Results for TNCO}

\begin{table}[h]
    \tiny
    \centering
    \caption{Total flop count in tensor-train network of various sizes. The compared methods are OE Greedy \cite{daniel2018opt}, CTG Greedy \cite{gray2021hyper}, and CTG Kahypar \cite{gray2021hyper}.}
    \begin{tabular}{|c|cccc|}
        \hline Size & OE Greedy  &  CTG Greedy  & CTG Kahypar & Ours \\
        \hline N=100 & $30.927$ & $30.705$ & $30.710$ & $\bm{30.401}$  \\
        N=200 & $61.030$  & $60.808$ & $60.810$ & $\bm{60.514}$ \\
        N=400 & $121.236$  & $121.014$ & $121.010$ & $\bm{120.701}$ \\
        N=600 & $181.442$  & $181.220$ & $181.220$ & $\bm{180.921}$  \\
        N=800 & $241.648$  & $241.426$ & $241.430$ & $\bm{241.127}$ \\
        N=1000 & $301.854$  & $301.632$ & $301.630$ & $\bm{301.342}$  \\
        N=1500 & -  & - & $452.150$ & $\bm{451.846}$  \\ 
        N=2000&- & - & $602.660$ & $\bm{602.375}$ \\
        \hline
    \end{tabular}
    \label{exp_table_tensor-train}
\end{table}

\begin{table}[htbp]
    \tiny
    \centering
    \caption{Total flop count in Sycamore circuit of various cycles. The compared methods are OE Greedy \cite{daniel2018opt}, CTG Greedy \cite{gray2021hyper}, CTG Kahypar \cite{gray2021hyper}, AC-QDP \cite{huang2020classical}, RL-TNCO \cite{meirom2022optimizing}, and MCPG \cite{chen2023mcpg}}
    \begin{tabular}{|c|ccccccc|}
        \hline Cycles & OE Greedy  &  CTG Greedy  & CTG Kahypar &AC-QDP& RL-TNCO & MCPG & Ours   \\
        \hline m=12 & $17.795$ & $17.065$ & $13.407$& $13.037$ &$10.736$ & $\bm{10.134}$ & $\bm{10.134}$\\
        m=14 & $19.679$  & $19.281$ & $14.149$ & $13.851$ & $12.869$ & $\bm{12.035}$ & $\bm{12.035}$ \\
        m=16 & $25.889$  & $23.152$ & $17.013$ & $17.061$& - & $13.986$ & $\bm{13.984}$ \\
        m=18 & $26.793$  & $23.569$ & $17.681$ & $17.412$&-& $17.133$ & $\bm{17.124}$  \\
        m=20 & $26.981  $  & $25.622$ & $18.825$ & $18.823$& $18.543$ & $18.173$ & $\bm{18.164}$ \\
        \hline
    \end{tabular}
    \label{exp_table_sycamore}
\end{table}

The experimental results of TNCO are shown in Table~\ref{exp_table_tensor-train} and Table~\ref{exp_table_sycamore}. The float counts are measured by taking $\log_{10}$. Table~\ref{exp_table_tensor-train} shows the contraction cost for the tensor-train network with nodes $N = 100, ..., 20000$. Our method achieves a reduction of $0.35$ order over the SOTA method CTG Kahypar \cite{gray2021hyper}. Table~\ref{exp_table_sycamore} shows the contraction cost for the Sycamore network with  $53$ qubits and cycles $m=12, 14, 16, 18, 20$. 
Our method achieves a reduction of orders 3.289, 2.120, 3.046, 0.568, and 0.667 over the SOTA method CTG Kahypar \cite{gray2021hyper}. Our method is also better than the new method MCPG \cite{chen2023mcpg} in large instances when m is no less than 16. 

\section{Conclusion and Future Works} \label{sec:conclusion}

In this paper, we propose a curriculum learning (CL) method for graph-based combinatorial optimizations (GCO) using the K-spin Ising model. These problems are formulated as quadratic unconstrained binary optimization by K-spin Ising model. To improve the performance, we use several techniques: curriculum learning (reduce the complexity), coordinate-wise optimization (improve the scalability) and massively parallel sampling (improve sampling efficiency). Finally, experimental results show that our approach achieves good performance. We only consider two GCO problems such as graph maxcut and TNCO. In fact, formulating many GCO problems using K-spin Ising model requires the tuning the weights for each type of constraints, which is an important issue. Solving these issues will be future work.


\end{document}